\documentclass[
]{ceurart}

\usepackage{listings}
\usepackage{booktabs}
\begin{document}

\copyrightyear{2026}
\copyrightclause{Copyright for this paper by its authors.
  Use permitted under Creative Commons License Attribution 4.0
  International (CC BY 4.0).}

\conference{CLiC-it 2026: Twelfth Italian Conference on Computational Linguistics,
  September 14--16, 2026, Palermo, Italy}

\title{Semantics over Structure -- On the Importance of Grounding Concept Embeddings}

\author[1]{Davide Cavicchini}[%
orcid=0009-0005-9662-8496,
email=davide.cavicchini@unitn.it,
]
\cormark[1]
\fnmark[1]

\author[1]{Yesun-Erdene Jargalsaikhan}[%
orcid=0009-0000-0366-3908,
email=y.jargalsaikhan@unitn.it,
]
\fnmark[1]
\address[1]{University of Trento, Via Calepina, 14, 38122 Trento TN, Italy}

\author[1]{Fausto Giunchiglia}[%
orcid=0000-0002-5903-6150,
email=fausto.giunchiglia@unitn.it,
]

\author[1]{Jacopo Staiano}[%
orcid=0000-0002-1260-4640,
email=jacopo.staiano@unitn.it,
]

\cortext[1]{Corresponding author.}
\fntext[1]{These authors contributed equally.}

\begin{abstract}
Large Language Models (LLMs) acquire world knowledge implicitly through textual patterns, resulting in latent representations that are opaque, difficult to inspect, and challenging to edit. 
This work investigates whether curated Knowledge Graphs (KGs) can serve as a controlled, editable semantic layer to ground these models. Using the Universal Knowledge Core (UKC), we generate Knowledge Graph Embeddings (KGEs) and test their ability to replicate the geometric structures, such as hierarchical orthogonality, found in LLM representations. 
To distinguish between genuine semantic alignment and mere high-dimensional artifacts, we introduce a "scrambled" version of the UKC that preserves graph statistics while destroying semantic relations. Our results demonstrate that while KGEs can successfully recreate the geometric properties of both true and scrambled worlds, the alignment between KGEs and LLM embeddings depends on the semantic integrity of the underlying graph. 
These findings suggest that curated knowledge bases can act as a valid 
semantic layer that is, by construction, inspectable and editable; a property we argue makes it a promising direction for correcting LLM representations.

Code is publicly available at this \href{https://github.com/DavidC001/UKC-concept-embedding/tree/CLiC-it}{link}.
\end{abstract}

\begin{keywords}
  Knowledge Graphs \sep
  Knowledge Graph Embedding \sep
  Lexical Databases \sep
  Large Language Models 
\end{keywords}

\maketitle

\section{Introduction}

Large Language Models acquire their understanding of the world through several stages of training, from self-supervised pretraining to tuning and alignment via supervised finetuning and reinforcement learning.
Therefore, every concept, relation, and inference in an LLM is shaped by the data used to train it. 
While powerful, the latent representations learned from this process carry a major vulnerability: any distortion, omission, or bias present in the training data is absorbed into the model's weights.

An LLM's representation of a concept is thus distributed across millions of parameters, and it is challenging to locate and edit it~\cite{meng2023locatingeditingfactualassociations}. While underpinning an LLM's expressiveness and capabilities, this also 
represents a problem: any flaw in an LLM's encoded knowledge of the world will directly affect its outputs.
Such lack of explicit control over semantic representations prompts a search for alternatives.

In contrast to LLMs, explicit knowledge representation models such as Knowledge Graphs allow the editing of wrong or outdated information by simple edge update operations.
Lexical knowledge bases such as WordNet~\cite{pwn}, BabelNet~\cite{NAVIGLI2012217babelnet}, and the Universal Knowledge Core (UKC)~\cite{giunchiglia2017understanding,giunchiglia2018one} provide formalized, human-curated graphs of words, senses, and relations.
Efficient Knowledge Graph Embedding methods such as \cite{TransE,kgerotate,tucker,chami2020low} have been developed to encode the information from Knowledge Bases: thus, if these structured representations display geometric properties similar to those that LLMs learn from raw text, they could serve as a controlled semantic layer.
In other words, they could be used as a complementary representation which allows to inspect, validate, and edit meaning without retraining the model.
We see this research line as complementary, rather than orthogonal, to current LLM development.

This follows from the Platonic representation hypothesis~\cite{huhPlatonicRepresentationHypothesis2024}, in which models trained on different data from the same "world" (ours) converge toward a shared representation.

Under this view, the embedding space of a curated knowledge graph and the embedding space of a language model should contain the same semantic structure.
If the hypothesis holds, we should be able to align the two.
LLMs encode additional information — pragmatic usage patterns, distributional nuance — that knowledge bases do not.
A controlled semantic layer is therefore not a replacement but a complement: a source of grounding that is by design inspectable and editable alongside the richer representations learned from text.

However, simply identifying a mapping between two high-dimensional spaces does not, on its own, prove that they share semantics:
such a mapping might result from the inherent flexibility of high-dimensional geometry rather than from a true structural alignment.
To distinguish between these possibilities, we need a negative control where we intentionally disrupt the graph while preserving key topological features: if alignment is present for the original graph but degrades under corruption, the mapping is capturing semantic information rather than artifacts of high-dimensional structure.

In this work, we test this hypothesis by first training RotE~\cite{chami2020low}, a Knowledge Graph Embedding model that encodes hierarchical and categorical relations in Euclidean space, on the UKC, and then test these representations under different conditions.
We address two research questions:
\begin{itemize}
    \item[] \textbf{RQ1:} Can KGEs capture the geometric structure that LLMs learn for categorical and hierarchical concepts?
    \item[] \textbf{RQ2:} Does the alignment between KGE and LLM representations depend on the correctness of the underlying graph, or does it survive when the graph structure is scrambled?
\end{itemize}
Evidence that RQ1 holds and that alignment breaks under scrambling (RQ2) would indicate that the semantic geometry of a curated knowledge base is recoverable from the representations of a language model — not as a statistical coincidence, but rather because both systems converge on the same underlying structure.

\section{Related Work}
Semantic representations in language models are largely driven by implicit statistical patterns, still several
methods for explicit conceptual grounding have recently been proposed.

Current LLMs, such as LLaMA~3~\cite{grattafioriLlama3Herd2024} and DeepSeek~V4~\cite{deepseekv4_2026}, rely on subword tokenization and next-token prediction to build their representations.
While effective for language modeling, these representations are learned from the pragmatic use of language in massive datasets, capturing distributional patterns rather than explicit semantic structure.
The resulting embedding space is opaque: there is no direct mechanism to inspect what a given vector encodes, nor to edit it without retraining or fine-tuning.
Any flaw in the representation is replicated during model use, with no clean approach to correct it.

Efforts to introduce lexical semantics have also explored the use of joint training with structured resources.
SenseBERT~\cite{levineSenseBERTDrivingSense2020} learns word-sense embeddings by combining masked language modeling with supersense prediction from WordNet.
While this adds a semantic objective, the resulting representations remain entangled with the language modeling loss.
The semantic component cannot be isolated for independent editing; any adjustment propagates through the joint objective in ways that are difficult to predict or control.

More recent works target embeddings at the concept level.
Unlike senses, concepts are language-independent~\cite{giunchiglia2023semantics}: they abstract away from how individual languages lexicalise meaning, capturing the underlying semantic unit shared across languages.
CoLLEGe~\cite{teehanCoLLEGeConceptEmbedding2024} derives concept embeddings from textual definitions using a pretrained encoder.
While these methods offer higher-level semantic grounding, they introduce a structural dependency: the concept representations are derived from an LLM, meaning they offer no external reference point against which they can be validated or corrected.
They inherit the limitations of the models they are intended to ground.

Knowledge Graph Embedding (KGE) models offer a fundamentally different path.
Rather than learning from text, models such as RotE~\cite{chami2020low} and TuckER~\cite{tucker} learn representations by optimizing for the structural relations encoded in a knowledge graph such as the UKC~\cite{giunchiglia2017understanding,giunchiglia2018one}.
The learning signal is the topology of human-curated semantic relations, not textual co-occurrence statistics.
This independence results in a critical property: the embedding space is editable by construction.
Correcting a relation requires changing a single edge in the graph and recomputing the affected embeddings.

The choice of knowledge graph determines what kind of semantic structure the embeddings can capture.
WordNet~\cite{pwn} organizes English words into synsets linked by lexical relations — hypernymy, meronymy, antonymy — making it well-suited for sense-level reasoning within a single language.
Freebase~\cite{bollackerFreebaseCollaborativelyCreated2008} and YAGO~\cite{yago} structure factual knowledge around entities, attributes, and real-world relationships, supporting entity-centric tasks such as question answering and information extraction.
The UKC~\cite{giunchiglia2017understanding,giunchiglia2018one} takes a different approach: its nodes are language-independent concepts, each clustering the synsets from different languages that express the same meaning, and its edges encode the semantic relations among these concepts directly.
This concept-level, language-agnostic design avoids the need for a hub language, which is the reason we decided to use it for semantic grounding.

\section{Methodology}

\begin{figure*}
    \centering
    \includegraphics[width=.85\linewidth]{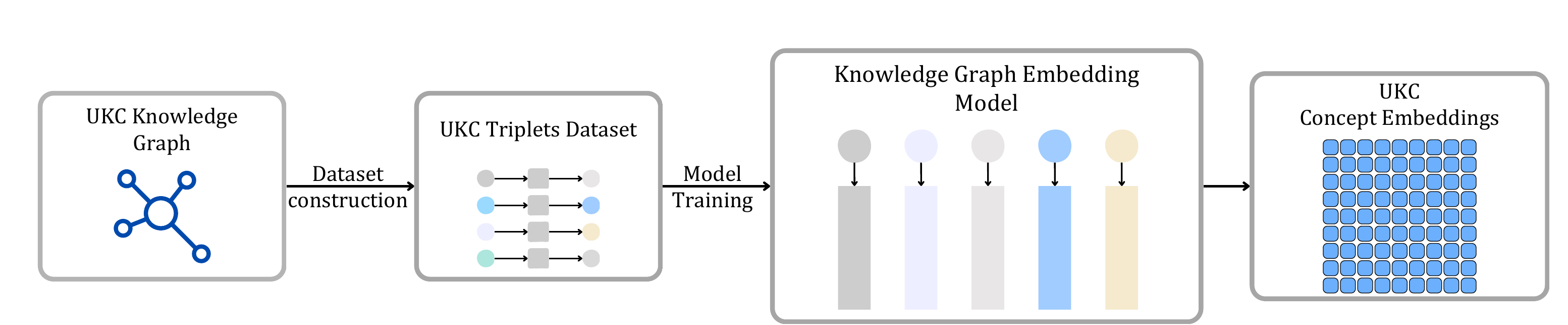}
    \caption{Overview of the concept embedding pipeline: transforming the UKC knowledge graph into a triplet dataset, training a Knowledge Graph Embedding (KGE) model, and generating the final concept embedding space.}
    \label{fig:KGE_pipeline}
\end{figure*}

In this work, we test whether 
formal knowledge representations such as the UKC can 
serve as a controllable semantic layer on top of LLMs.
Using only information coming from the UKC graph, we aim to develop representations that have a mirror in LLM-discovered structures of the world.
Afterward, we test whether using a "made-up"
(i.e. scrambled) worldview causes such alignment to fall apart.
By completing this step, we can claim that the UKC serves as an alternative semantic modality, providing a controlled interface through which the internal representations of LLMs can be corrected, edited, or debiased.
We embed the concepts represented in the UKC via link prediction with RotE~\cite{chami2020low};
this allows us to isolate the training signal from the semantics contained in the graph structure.
Creating an embedding space where two nodes $s$ and $t$ linked by a relation $r$ in the UKC graph can be mapped from one another via an oriented, relation-specific transformation $f_r(\theta,\cdot)$, with learnable parameters $\theta$.
In particular, RotE~\cite{chami2020low} uses rotations as transformation functions for the relations in the graph.
It was selected on the basis of link-prediction performance on a held-out set of UKC triples, among the models we evaluated.
The concept embedding pipeline is shown in Figure~\ref{fig:KGE_pipeline}.

\subsection{Data}
From the UKC, we extract all directed semantic relations as triples $(h, r, t)$ and derive two distinct datasets: one used to test the representations of the "true" world and the second to test the representations of a made-up "fake" world. 

\paragraph{UKC\_original}
Our starting point is the unmodified UKC graph on which we apply two structural refinements.
Nouns in the UKC are already anchored to an \texttt{entity} root through hypernymy chains; we extend this design to the remaining open-class categories by introducing explicit root nodes for adverbs, adjectives, and verbs.

We then prune disconnected components by traversing the hypernymy subgraph and retaining only concepts reachable through hypernym/hyponym relations of the resulting four roots, ensuring the final graph forms a single connected structure.
The resulting dataset contains the full set of cleaned, semantically coherent triples from the UKC.

\paragraph{UKC\_control}
To build the "fake world" control, we scramble the UKC graph while preserving its structural statistics.
For each relation type, we take the set of tail concepts and randomly reassign them to the head concepts, destroying any genuine semantic connection while keeping the following properties identical to \texttt{UKC\_original}: the number of entities, the number of triples, the in-degree and out-degree distributions, and the frequency of each relation type.
This is highlighted in Table~\ref{tab:triplesdataset}.
The scrambled graph has the same shape as the original — the same nodes, the same edge count, the same degree patterns — but none of its edges carry the semantic content that human curators encoded.

\begin{table}
\centering
\caption{Statistics of \texttt{UKC\_original} and \texttt{UKC\_control} datasets.}
\label{tab:triplesdataset}
\begin{tabular}{l|c|c}
\toprule
 & \textbf{UKC\_original} & \textbf{UKC\_control}\\
\midrule
\textbf{\# triples}   & 131460 & 131460 \\
\textbf{\# concepts}  & 110420 & 110420 \\
\midrule
\textbf{\# samples per relation} & & \\
\textit{hyponym}            &  112003   &  112003   \\  %
\textit{member meronym}     &  11666    &  11666    \\  %
\textit{part meronym}       &  5257     &  5257     \\  %
\textit{attribute}          &  1742     &  1742     \\  %
\textit{substance meronym}  &  792      &  792      \\  %
\bottomrule
\end{tabular}
\end{table}

\paragraph{Training Setup}
We trained a model per dataset for $50$ epochs with validation every $3$ epochs and early stopping patience set at $5$.
The embedding size was set to $500$, with batch size $128$ and negative sample size $10000$.
We use the \texttt{AdamW} optimizer with learning rate $0.001$ and reduce factor of $0.5$.

\subsection{Evaluation}
\label{sec:meth_eval}
To answer our research questions, we design experiments on \textbf{geometry} and \textbf{alignment}.
The former aims to test if we can reliably recreate the same structures learned by LLMs from an oracle (the UKC world view).
The latter investigates whether these representations match those learned by the LLM,  motivating our effort to provide them with a more principled foundation rather than relying on the model to infer semantics solely from its training text.

\subsubsection{Geometrical Structure}
\label{sec:meth_geom}

\begin{figure}
    \centering
    \includegraphics[width=0.75\linewidth]{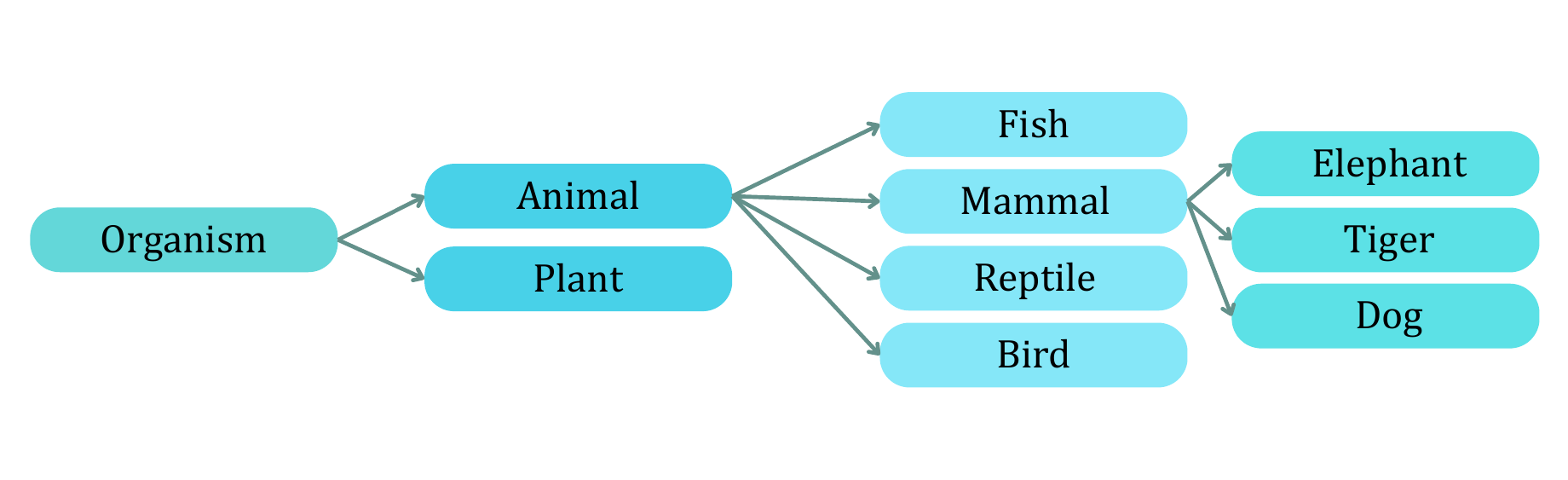}
    \caption{Example of a hierarchical concept structure within a knowledge graph.}
    \label{fig:hierarchy}
\end{figure}

We first experiment with the geometric structure of the trained embedding spaces, building on the theories presented in~\cite{geominllm}: in this work, the authors claim that LLMs encode categorical information that is naturally represented as a hierarchy, depicted in Figure~\ref{fig:hierarchy}, as orthogonal vectors within their representation space; then,
they define a set of experiments on the embeddings associated to the words in the synsets of WordNet to test their hypothesis.
We closely follow their procedure and replicate three of their experiments, using the embeddings trained on the "true" and "fake" representations of the world derived from the UKC.

The first experiment verifies the \textbf{Existence of Vector Representation for Binary Features}, testing whether a linear vector representation exists in our UKC-grounded embeddings for each concept category.
To replicate~\cite{geominllm}, 
we define $\mathcal{Y}(c)$ as the set of concept embeddings reachable from concept $c$ via the hyponym relation in the UKC graph.
Notably, we run the experiments only for those concepts whose set has at least $25$ elements.
Then, $\mathcal{Y}(c)$ is split into a $70\%$/$30\%$ train/test split, used to estimate the feature direction $\bar{\ell}_w$ via LDA, which in turn are used to project the test word unembeddings using $\bar{\ell}_w / \|\bar{\ell}_w\|^2$.
This, intuitively, counts how many times the feature direction is contained in each concept vector.
A value near 1 confirms the direction is present and thus the category is linearly represented; near 0 indicates its absence.

We then move our attention to the \textbf{Relationship Between the Vector Representations of Binary Features}.
Here, we use the computed LDA vectors to verify that they correctly encode for the structure present in the UKC.
This requires that two concepts close in the hyponym-only graph score with a high cosine similarity.
Allowing for similar patterns to emerge between the cosine similarity matrix and the pairwise distances in the UKC hyponym-only graph.

To conclude, we replicate the test for Theorem 8 from \cite{geominllm}, stating that the hierarchy in the representation space of LLMs is encoded as \textbf{orthogonality}.
Following them, we test this by computing the cosine similarity between $\bar\ell_\texttt{parent}$ and $\bar\ell_\texttt{child}-\bar\ell_\texttt{parent}$ which should fall close to 0 if orthogonality is present.
To ensure this result is not just a consequence of high-dimensionality, we followed \cite{geominllm} by testing against a randomly selected parent vector.

\subsubsection{Representation Alignment}
\label{sec:align}
After establishing the internal geometric consistency of our KGEs, we now move to evaluate their validity by testing their alignment with the representations learned by a pre-trained LLM.  
The objective is to determine if the semantic structures encoded in the UKC correspond to the implicit structures the LLM discovers through language usage.
We test this by attempting to map the LLM's contextual representations into the KGE embedding space. 
Specifically, for a given concept, we provide the LLM with a textual gloss (definition) and extract its resulting embedding. 
We then measure the success of mapping this LLM-derived vector into the manifold learned by the KGE model.

\begin{figure}
    \centering
    \includegraphics[width=.9\linewidth]{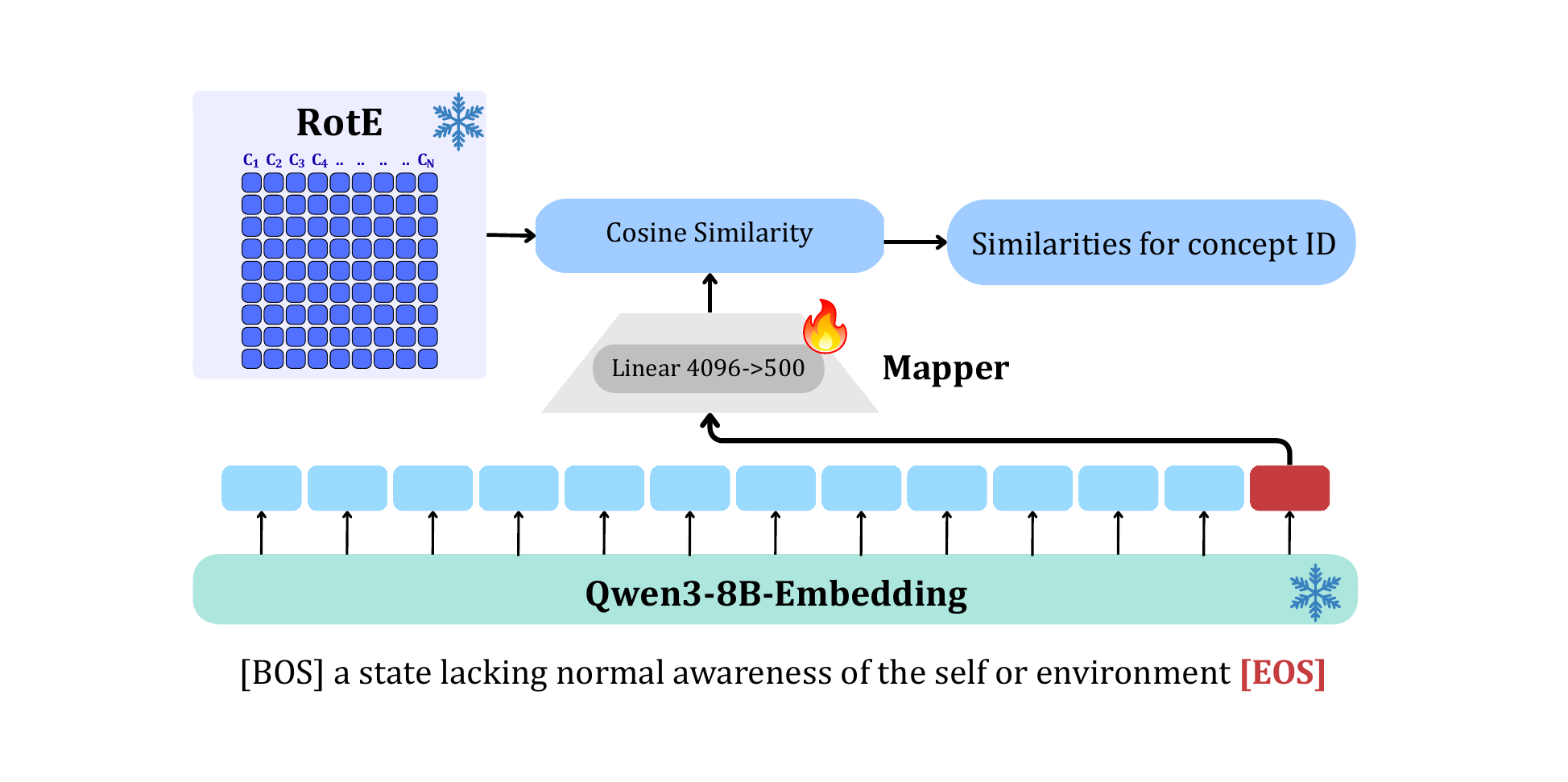}
    \caption{Architecture for the Alignment experiment. }
    \label{fig:mapper}
\end{figure}

A single linear layer (Figure~\ref{fig:mapper}) maps the sentence-level representation produced by a sentence encoder from the concept gloss to a vector matching the dimensionality of the UKC concept embeddings. 
To align the mapped glosses with the concept embeddings, we optimize the InfoNCE loss using cosine similarity and temperature scaling, treating other batch samples as negatives.
To evaluate performance, we use the cosine similarity between the mapped embedding and the concept embeddings to predict their association. 
We then calculate the geodesic distance between the predicted and correct concept; this metric accounts for the specialized nature of the UKC, where a successful alignment should orient the representation toward the correct semantic sub-tree even if the model misses fine-grained details of specialized concepts.
For this experiment, we collected all available concept–gloss pairs from the UKC into a dataset, yielding a total of $110,314$ samples, and trained our models using a 70\%/30\% train/test split.
We evaluate the alignment mapping with four text encoders with different scales and model families: Qwen3-Embedding-8B~\cite{zhangQwen3EmbeddingAdvancing2025} (8B decoder-based), RoBERTa-large~\cite{liu2019robertarobustlyoptimizedbert} (355M encoder-based), XLM-R-large~\cite{conneauUnsupervisedCrosslingualRepresentation2019} (560M encoder-based), and DistilBERT-base-uncased~\cite{sanhDistilBERTDistilledVersion2020} (66M encoder-based).
We use the AdamW optimizer with PyTorch standard parametrization to train the linear layer parameters, temperature scaling with $\tau=0.07$, batch size $N=40000$, and run the training for $100$ epochs.

To ensure the results are attributable to the UKC semantics, rather than merely high-dimensional structured embeddings, we employ the \texttt{UKC\_control} dataset as a critical negative control. 
If the alignment is driven by the shared semantic content of the graph, the mapping should be successful for \texttt{UKC\_original} but fail for the scrambled \texttt{UKC\_control}. 
The degradation in alignment under the scrambled condition would indicate that the mapping is sensitive to the specific semantic relations of the UKC, providing support for the UKC's role as a valid semantic grounding layer.

\section{Results}
\label{sec:results}
To validate the proposed semantic-driven concept embeddings,
we first assess the embeddings' ability to reconstruct the hierarchical and categorical topologies of the UKC (RQ1); then, we  investigate whether these topologies correspond to the LLM's representation space (RQ2), specifically testing whether such mapping is sensitive to the semantic content of the underlying graph.

\subsection{Geometry}
\label{geom_res}
As presented in Section~\ref{sec:meth_geom}, we replicate the three key experiments from~\cite{geominllm}, applying them to both the \texttt{UKC\_original} and \texttt{UKC\_control} datasets to test our ability to construct arbitrary consistent embedding space with both correct and intentionally wrong semantic.

\begin{figure}
    \centering
    \includegraphics[width=0.75\linewidth]{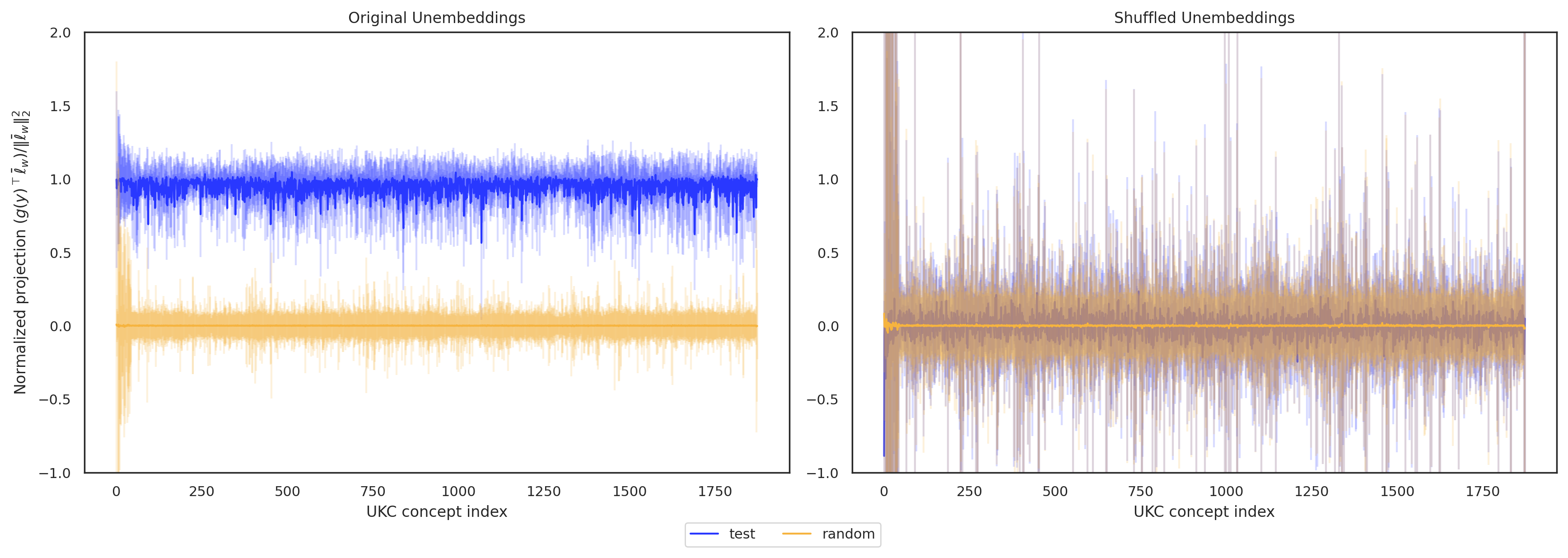}
    \caption{Normalized projection of test concept embeddings onto LDA-estimated category directions for the \texttt{UKC\_original} dataset.}
    \label{fig:binary_true}
\end{figure}

\begin{figure}
    \centering
    \includegraphics[width=0.75\linewidth]{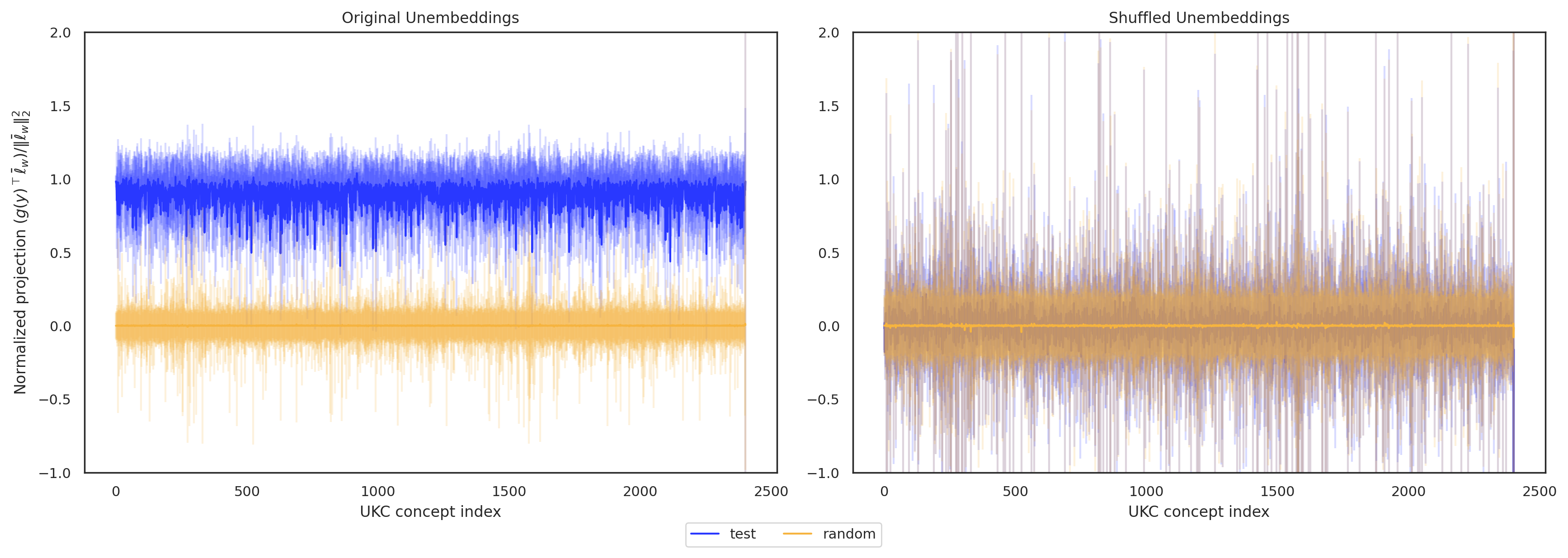}
    \caption{Normalized projection of test concept embeddings onto LDA-estimated category directions for the \texttt{UKC\_control} dataset.}
    \label{fig:binary_rnd}
\end{figure}

\paragraph{Existence of Vector Representation for Binary Features}
Figures~\ref{fig:binary_true} and~\ref{fig:binary_rnd} plot the projection values that result from fitting the left-out test vectors to the trained LDA category directions.
It can be observed how the UKC-computed embeddings develop linear patterns to encode categories, obtaining for the \texttt{UKC\_original} a mean value of $0.945$ on the held-out concepts.
Notably, this holds for both \texttt{UKC\_original} and \texttt{UKC\_control}, 
thus assuring us that both are learning the semantic knowledge encoded by the corresponding KG.
As in the original paper, we use the same concept matrix whose rows have been randomly shuffled as baseline, resulting in an embedding space where there is no clear structure, where LDA vectors fitted on the training set are not present in the left-out concepts.


\begin{figure}
    \centering
    \includegraphics[width=0.9\linewidth]{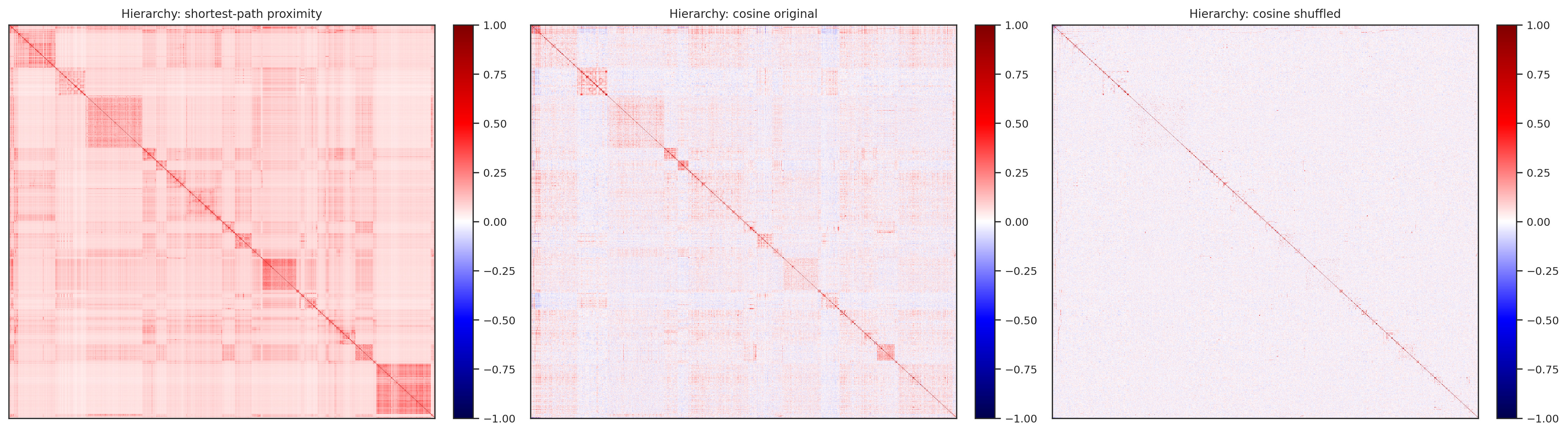}
    \caption{UKC graph structure (left) is visible in the cosine similarity matrix of \texttt{UKC\_original} embeddings (middle), contrary to the shuffled baseline (right). Mirrors Figure 4 from~\cite{geominllm}.}
    \label{fig:heat_true}
\end{figure}

\begin{figure}
    \centering
    \includegraphics[width=0.9\linewidth]{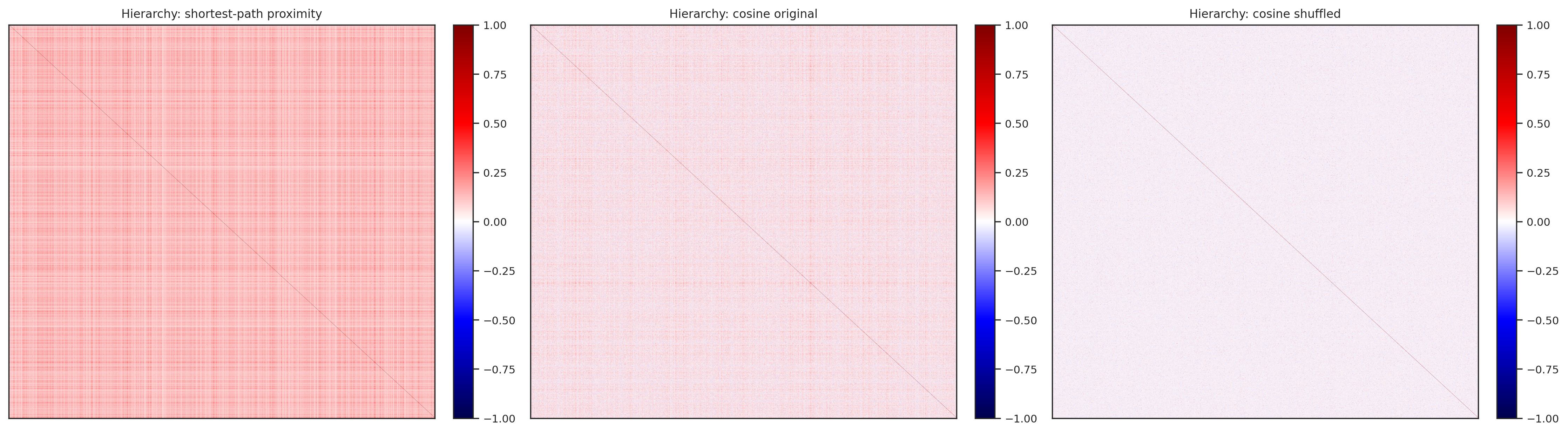}
    \caption{\texttt{UKC\_control} graph structure (left) is visible in the cosine similarity matrix of \texttt{UKC\_control} embeddings (middle), contrary to the shuffled baseline (right). Mirrors Figure 4 from~\cite{geominllm}.}
    \label{fig:heat_rnd}
\end{figure}

\paragraph{Relationship Between the Vector Representations of Binary Features}
As second control, we look at the normalized pairwise concept distance and the computed LDA vectors cosine similarity matrix.
Looking at Figures \ref{fig:heat_true} and \ref{fig:heat_rnd}, we observe similar patterns:
the same "structures" can be identified in the heatmaps pertaining to UKC (left) and graph embedding (middle) heatmaps, but not for the shuffled baseline (right).
While \texttt{UKC\_control} does not show a clear structure we can still make out a checkered pattern that is also present in the cosine similarity matrix, further validating our ability to create these embedding spaces for an arbitrary world.


\begin{figure}
    \centering
    \includegraphics[width=0.9\linewidth]{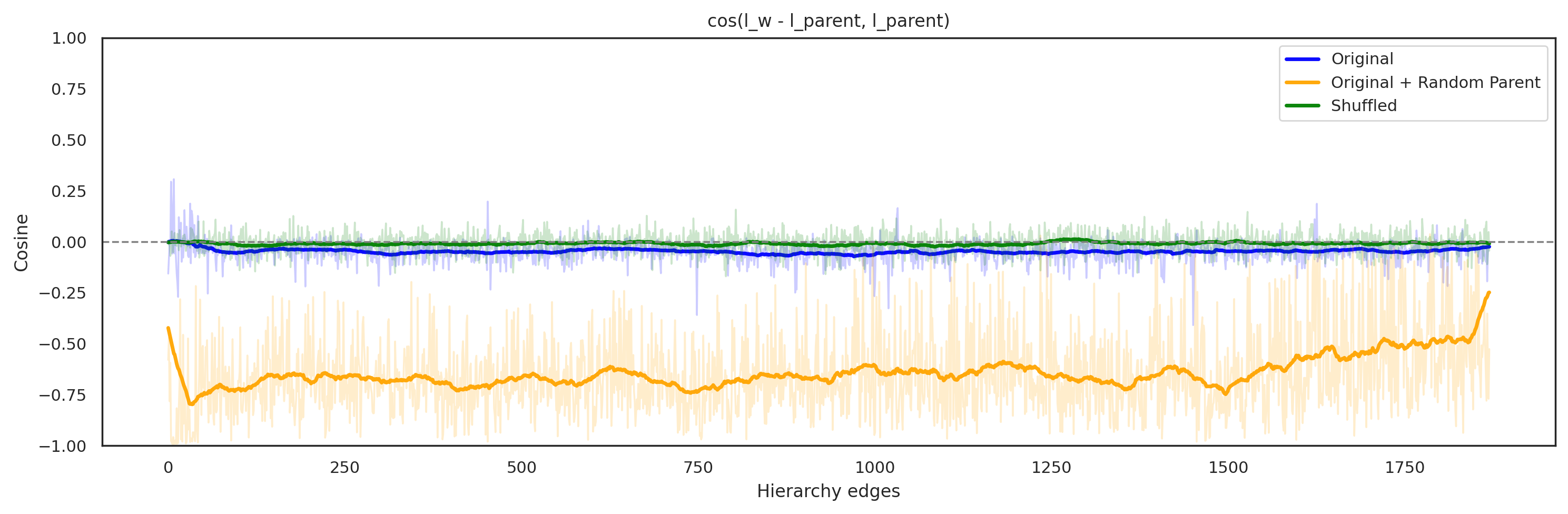}
    \caption{Cosine similarity between parent vectors and child-parent difference vectors for the \texttt{UKC\_original} embeddings, confirming the presence of hierarchical orthogonality. Mirrors Figure 5 in~\cite{geominllm}}.
    \label{fig:orth_true}
\end{figure}

\begin{figure}
    \centering
    \includegraphics[width=0.9\linewidth]{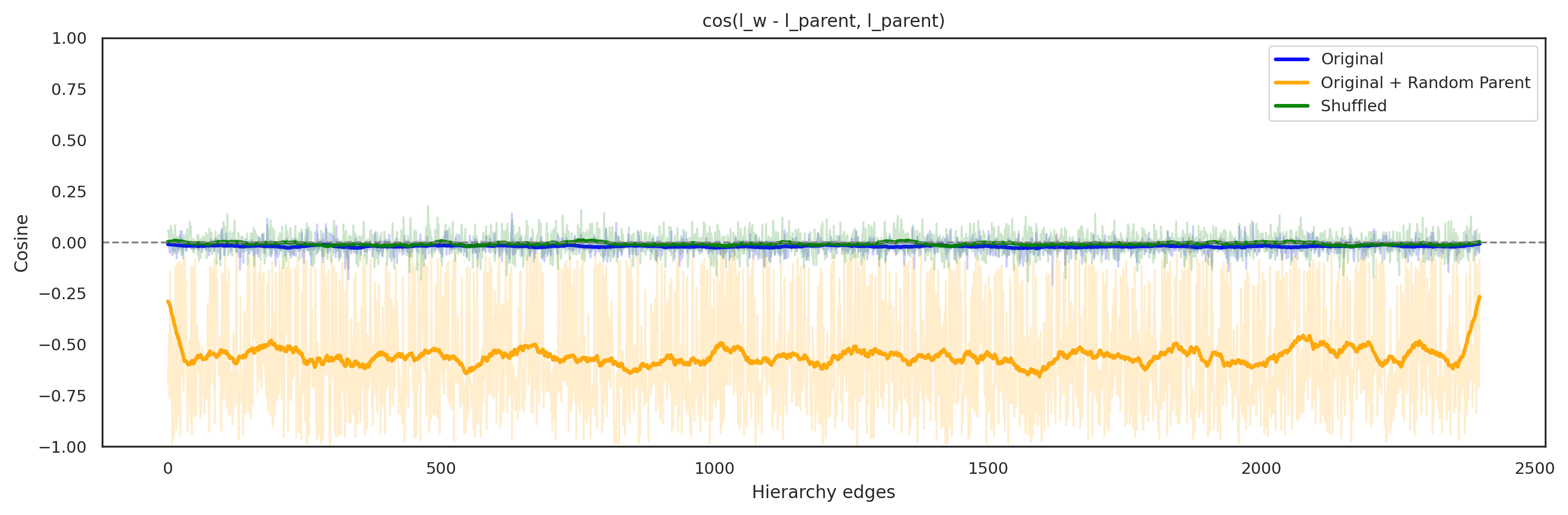}
    \caption{Cosine similarity between parent vectors and child-parent difference vectors for the \texttt{UKC\_control} embeddings, confirming the presence of hierarchical orthogonality. Mirrors Figure 5 in~\cite{geominllm}}
    \label{fig:orth_rnd}
\end{figure}

\paragraph{Hierarchical Orthogonality}
Similarly to the previous experiments, Figures \ref{fig:orth_true} and \ref{fig:orth_rnd} successfully replicate the same results from \cite{geominllm} for both UKC versions.
This experiment allows us to claim that we successfully replicated the same orthogonality structures that LLMs use to encode hierarchical information inside their weights.
Crucially, we recreated these structures using \textbf{only} the UKC graph information, without any outside information: thus,
in the future, should an error in the UKC be found, there would be no need to inspect the LLM training data or try to fix a billion-parameter model; more efficiently, we'll only have to update the graph edges and train our embeddings.


\paragraph{Same World, Different Views}
As an additional control, we applied the first two experiments using the \texttt{UKC\_control} embeddings on the \texttt{UKC\_original} graph structure.
This can be seen as a sanity check, where we ensure that the results do not come from structural information such as the in/out-degree of the nodes, but rather from the semantic relations of the graph used.

\begin{figure}
    \centering
    \includegraphics[width=0.9\linewidth]{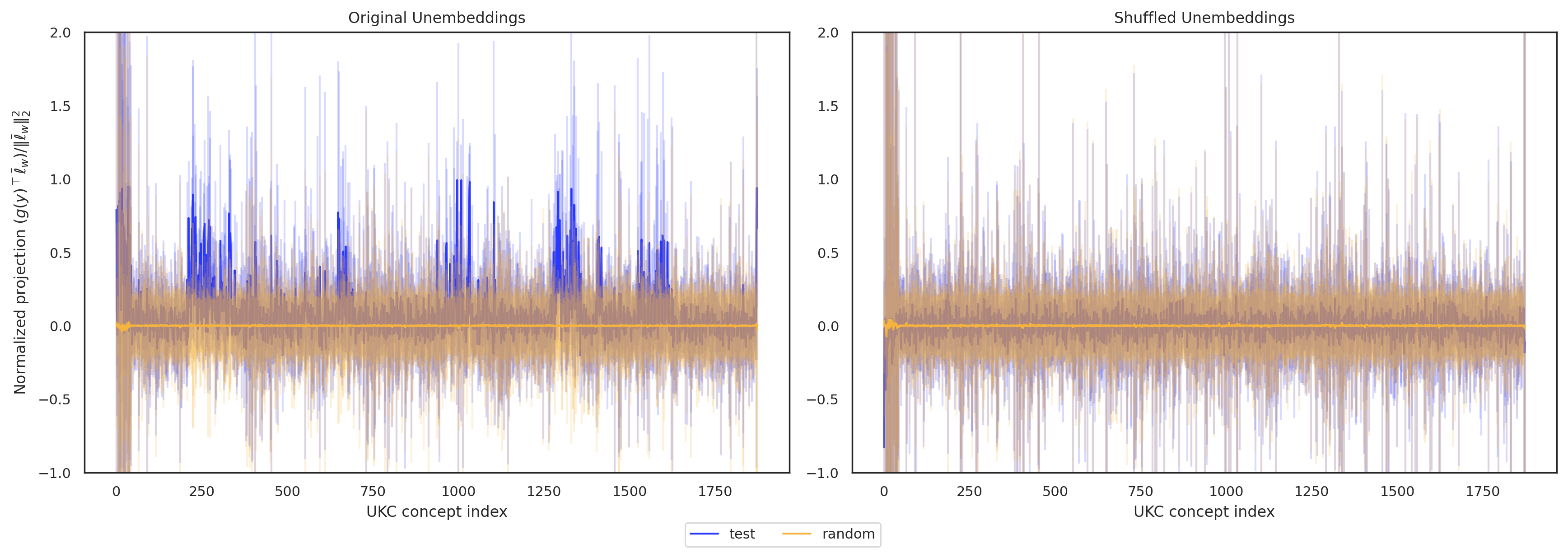}
    \caption{LDA projection of \texttt{UKC\_control} embeddings when evaluated using the \texttt{UKC\_original} graph structure}
    \label{fig:binary_rnd_true}
\end{figure}

\begin{figure}
    \centering
    \includegraphics[width=0.9\linewidth]{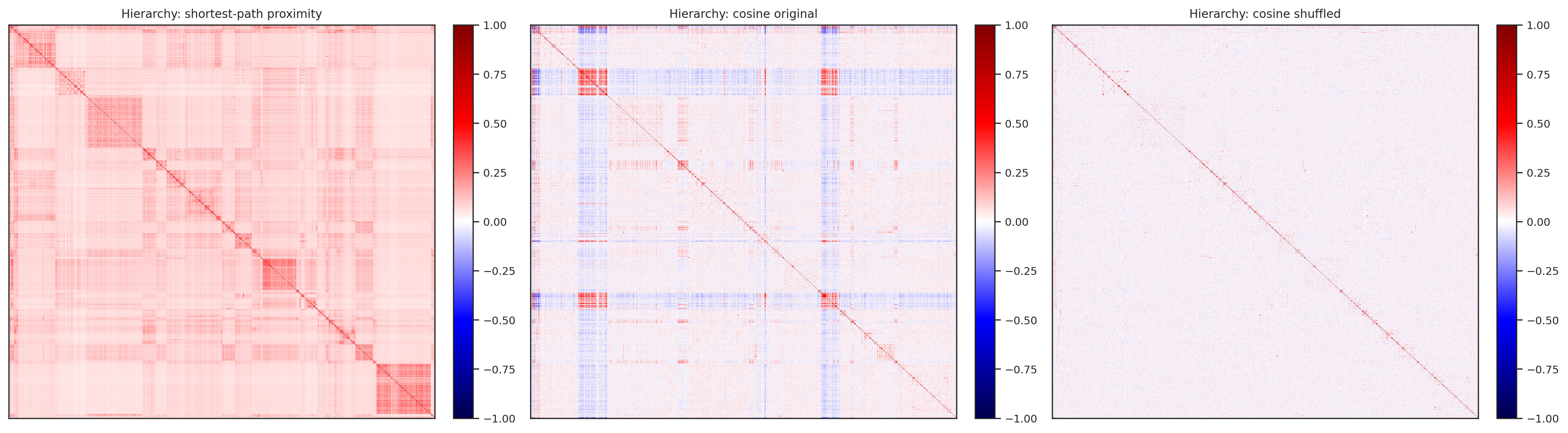}
    \caption{Cosine similarity matrix of \texttt{UKC\_control} embeddings evaluated against the \texttt{UKC\_original} graph.}
    \label{fig:heat_rnd_true}
\end{figure}

The results confirm that the categorical directions are not recoverable (Figure~\ref{fig:binary_rnd_true}) and the cosine matrix (Figure~\ref{fig:heat_rnd_true}) does not show a clear structure.
We can thus conclude that the embeddings are not merely encoding superficial structural patterns, but are actually being structured with the intended semantics from the UKC graph version used for training.


\subsection{Alignment}
\label{sec:align_res}
We now assess the alignment between the KGE representations and the LLM's contextual embeddings.
Following the setup explained in Section~\ref{sec:align}, we use geodesic distance to determine if the mapping between these two spaces is sensitive to the semantic integrity of the underlying UKC structure.

\begin{figure}
    \centering
    \includegraphics[width=0.48\linewidth]{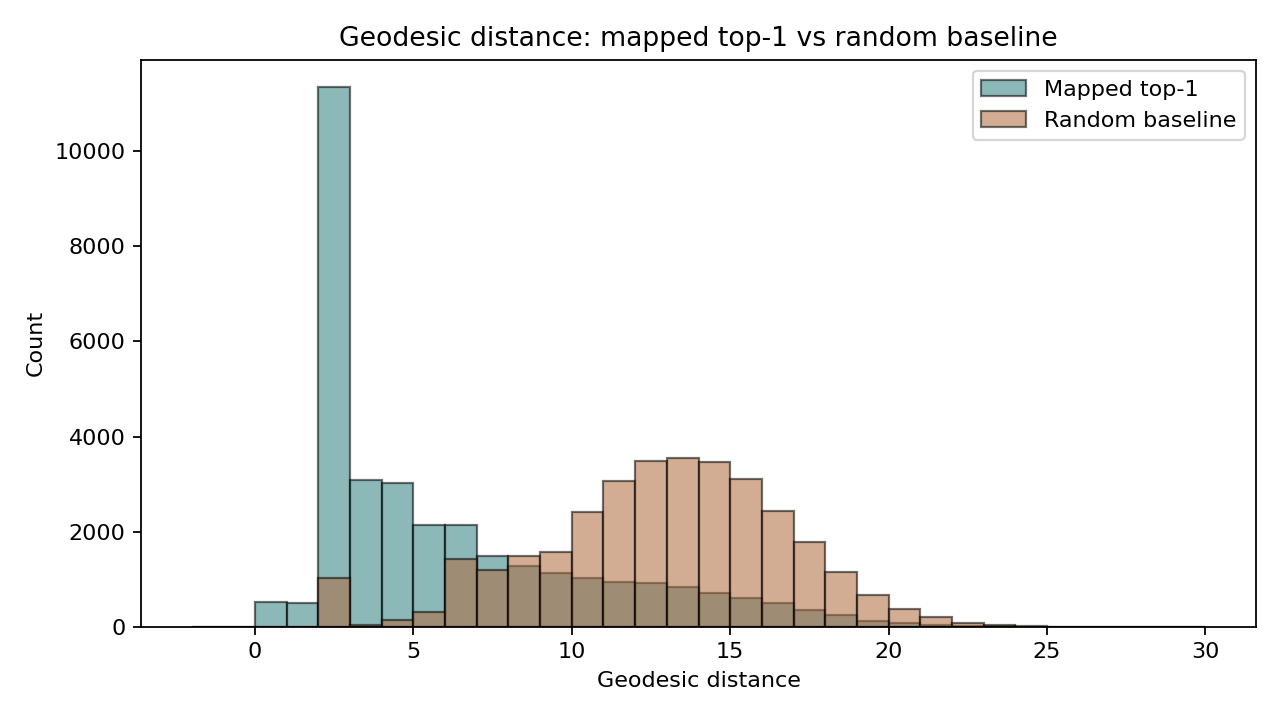}
    \includegraphics[width=0.48\linewidth]{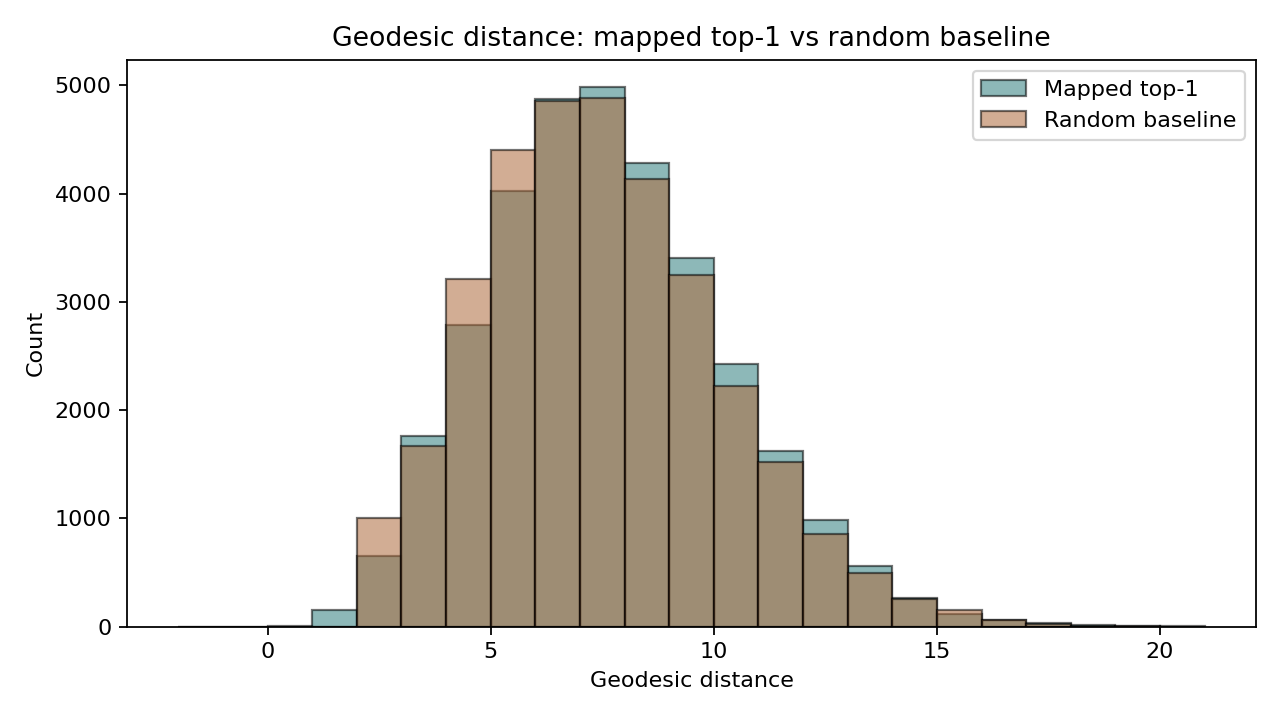}
    \caption{Geodesic distance of mapped vs random baseline on the test set for \texttt{UKC\_original} (left) and \texttt{UKC\_control} (right) gloss-embedding pairs evaluated on their respective graph structures.}
    \label{fig:mapping_res}
\end{figure}

The obtained geodesic distances for the test concepts using the Qwen model are visualized in Figure~\ref{fig:mapping_res} compared to a random baseline.
Both are computed using their respective graphs, while the associations between gloss and concept is the same for both.
In the experiments with the \texttt{UKC\_original}-trained model (left) we can see that the mapping head is successful in learning how to extract the semantic information out of the LLM encodings and map them to our space.

Conversely, the experiments with the \texttt{UKC\_control}-trained model (right) clearly show the opposite: while the LLM encodes the semantic signal — as demonstrated by the previous experiment — it fails to map to the structure of this fake world.

\begin{figure}
    \centering
    \includegraphics[width=0.48\linewidth]{images/alignment/map_geodist_true.png}
    \includegraphics[width=0.48\linewidth]{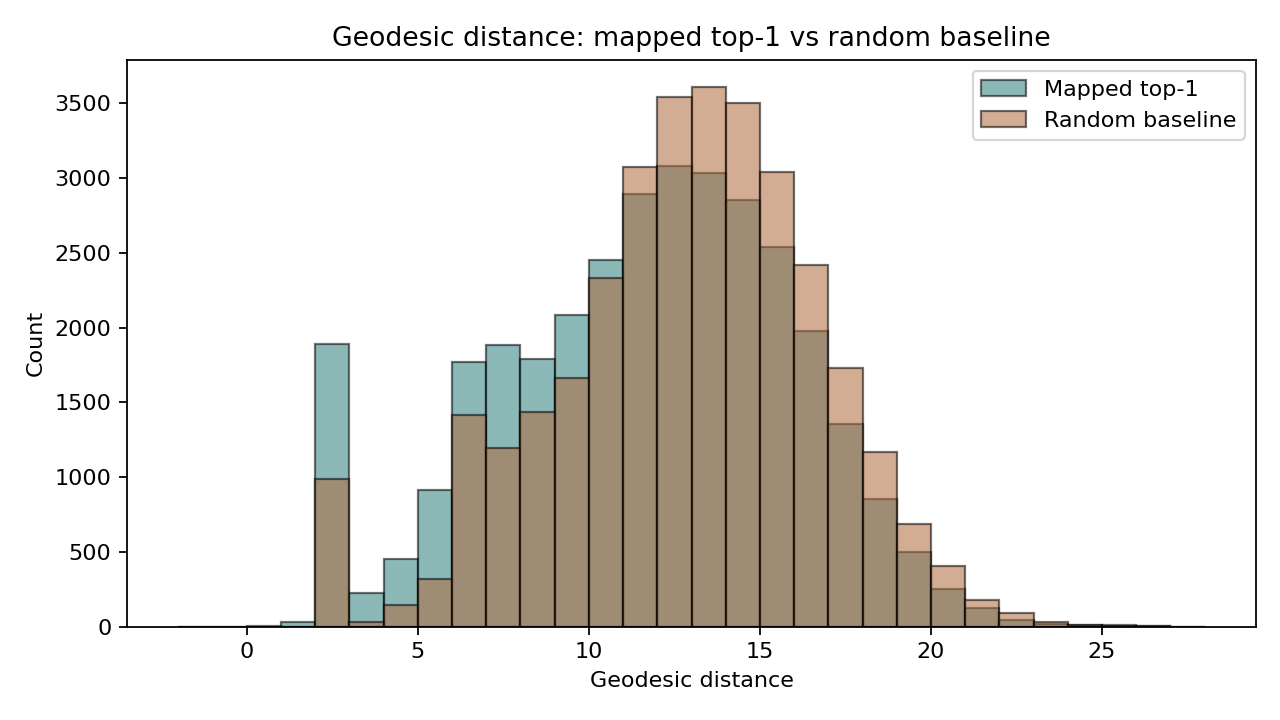}
    \caption{Geodesic distance of mapped vs random baseline on the test set of the \texttt{UKC\_original} (left) and \texttt{UKC\_control} (right) gloss-embedding pairs evaluated on the \texttt{UKC\_original} graph for geodesic distance computation.}
    \label{fig:mapping_res_rnd_true}
\end{figure}

To dispel also the doubt that a confounding factor might be coming from evaluating the mapping using two different graphs for computing the geodesic distance, we also run the evaluation using the \texttt{UKC\_control} embeddings on the \texttt{UKC\_original} graph.
The results in Figure~\ref{fig:mapping_res_rnd_true} further confirm our findings.

Table~\ref{tab:alignment} reports alignment across all four text encoders using the \texttt{UKC\_original} graph.
All four map gloss embeddings substantially closer to the correct concept than the random baseline, reducing mean geodesic distance by 43.3--54.7\%. 
The alignable geometry is therefore not a property of scale or of a single model family. 
Our embeddings can map semantic information of the UKC graph onto models ranging from encoder-only to decoder-only architectures and different scales.
By contrast, the mapping trained on \texttt{UKC\_control} on the Qwen model reduces mean distance by only 9.5\% over random. 
The encoder architecture moves the result by 11.4 percentage points; corrupting the graph's semantics moves it by 45.2. 
The determining variable is the semantic integrity of the underlying graph, not the underlying text model.

\begin{table}[t]
  \caption{Alignment quality across text encoders. Geodesic distances (lower
  is better) between the mapped gloss embedding and the target concept,
  computed on the \texttt{UKC\_original} graph. $\Delta$ is the relative reduction in mean distance.}
  \label{tab:alignment}
  \centering
  \begin{tabular}{llrrrrr}
    \toprule
    Encoder & Params & Mean & SD & $\Delta$ \\
    \midrule
    Qwen3-Embedding-8B  & 8B & \textbf{5.57} & 4.45 & $-54.7\%$ \\
    XLM-R-large         & 560M  & 6.84 & 4.58 & $-44.3\%$ \\
    RoBERTa-large       & 355M  & 6.76 & 4.68 & $-45.0\%$ \\
    DistilBERT-base     & 66M   & 6.97 & 4.48 & $-43.3\%$ \\
    \midrule
    Qwen3-Embedding-8B (UKC\_control) & 8B & 11.13 & 4.35 &  $-9.5\%$ \\
    Random baseline     & --    & 12.29 & 3.96 & -- \\
    \bottomrule
  \end{tabular}
\end{table}

\section{Conclusions}
Large Language Models learn their representations purely from text, inheriting any distortion and bias present in the data used for their training.
In this work, we explored a research direction alternative to this paradigm, by separating the understanding of the semantics of the world from the pragmatic use of language.
We argue for the disentanglement of what a LLM should learn via textual examples from what it can derive from an explicit source of knowledge representation.
We focused on the semantics encoded by the UKC~\cite{giunchiglia2017understanding,giunchiglia2018one} and devised experiments to answer our two research questions.

On \textbf{RQ1}, we found that RotE trained on UKC triples alone develops the same geometric structure that LLMs use for categorical and hierarchical concepts.
This result was true for both unmodified UKC graph and the "fake" one, demonstrating that we can encode arbitrary semantic information that have geometrical parallels with the ones that LLMs use.

However, replicating them is not enough: we wanted to also test, through \textbf{RQ2}, whether they could actually be used together with LLMs and whether the actual semantics of the graph matter or it was enough to have a superficial high-dimensional structure.
The \texttt{UKC\_control} experiment showed that alignment between KGE and LLM representations depends on the semantic correctness of the underlying graph, further motivating our position.
This holds across four text encoders spanning 66M to 8B parameters and both encoder and decoder based architectures (Table~\ref{tab:alignment}), indicating that the alignable geometry is a property of the semantic graph rather than of any particular text model.

These findings support treating knowledge bases like the UKC as a semantic representation complementary to that of LLMs, one whose semantics can be inspected, validated, and edited by design.
When a concept is wrong or becomes outdated, the graph can be edited and the embeddings are recomputed, complementing in an efficient manner the rich but opaque representations learned by LLMs from text with a controllable semantic layer.

\section{Limitations}
This work explores the use of knowledge representation resources such as the UKC graph to encode geometric structures parallel to those of LLMs and that their alignment depends on the resource correctness. 
The studies reported herein are limited to English, even though the resources and methodologies used can be directly applied to other languages or multi/cross-lingual settings. 
Our corruption control scrambles all relational edges; from this, we establish that alignment does not arise spuriously between arbitrary high-dimensional spaces, but not how it degrades as semantic integrity decreases. 
A graded sweep over partial scrambling rates would give a continuous measure.
Use of the proposed embeddings for injection/steering is not explored and left for future works.

\begin{acknowledgments}
    The work described in this presentation has been conducted within the project TRUMAN. The research leading to these results has received funding from HORIZON-CL4-2024-HUMAN-03, under Grant Agreement no 101214000.
  
\end{acknowledgments}

\section*{Declaration on Generative AI}
 During the preparation of this work, the author(s) used Grammarly to: Grammar and spelling check. 
 Additionally, Gemma4, and DeepSeek V4 were used for content enhancement and improving writing style.
 After using these tool(s)/service(s), the author(s) reviewed and edited the content as needed and take(s) full responsibility for the publication’s content.

\bibliography{sample-ceur}

\appendix

\end{document}